\documentclass[11pt]{article}
\usepackage[T1]{fontenc}
\usepackage[utf8]{inputenc}
\usepackage{mathptmx}
\usepackage[a4paper,margin=1in]{geometry}
\usepackage{amsmath,amssymb}
\usepackage{graphicx}
\usepackage{array,booktabs}
\usepackage{caption}
\usepackage{placeins}
\usepackage[numbers,sort&compress]{natbib}
\usepackage{microtype}
\usepackage[hidelinks]{hyperref}
\newcolumntype{C}[1]{>{\centering\arraybackslash}p{#1}}
\hypersetup{pdftitle={Hyperspectral imaging and explainable deep learning for classifying surface conditions of silicon PV panels: Class-specific gains over RGB}}

\title{\textbf{Hyperspectral imaging and explainable deep learning for classifying surface conditions of silicon PV panels: Class-specific gains over RGB}}
\author{Alireza~Fathi~Beiraghvandi$^{\mathrm{a}}$,
Arezo~Golchini$^{\mathrm{b}}$,
Melika~Mehrvarz$^{\mathrm{a}}$,\\
Behrooz~Nasihatkon$^{\mathrm{c}}$,
Mohsen~Babamoradi$^{\mathrm{b}}$,
Mahmoud~Samadpour$^{\mathrm{a},*}$\\[1ex]
\small $^{\mathrm{a}}$Physics Department, K. N. Toosi University of Technology, Tehran, Iran\\
\small $^{\mathrm{b}}$Department of Physics, Iran University of Science and Technology, Tehran, 16846--13114, Iran\\
\small $^{\mathrm{c}}$Faculty of Computer Engineering, K. N. Toosi University of Technology, Tehran, Iran\\[1ex]
\small $^{*}$\href{mailto:samadpour@kntu.ac.ir}{samadpour@kntu.ac.ir}}
\date{}

\begin{document}
\maketitle

\begin{abstract}
Soiling and shading both reduce the power output from silicon PV panels and necessitate different forms of maintenance. Conventional RGB imagery has only three color channels, which can make it difficult to distinguish between soiling and shading. This study compares visible--near infrared (VNIR) hyperspectral imaging with RGB imaging for classifying PV panel surfaces into three categories: Reference, Soiling, and Shadow. We use explainable deep learning to examine where and why hyperspectral data add value.

We classified the hyperspectral cubes (226 $\times$ 50 pixels, 496 bands spanning approximately 403--946~nm) and RGB images recorded by the same camera using three architectures: a CNN, an ImageNet-pretrained MobileNetV2, and a sequential CNN--MobileNetV2 hybrid in which a CNN pre-processing block precedes the MobileNetV2 backbone. Under stratified five-fold cross-validation, the CNN--MobileNetV2 hybrid with hyperspectral input achieved the highest performance (accuracy 0.975, Macro-F1 0.976, Macro-AUC 0.996). Hyperspectral input increased MobileNetV2 accuracy from 0.921 to 0.969 and the hybrid's from 0.963 to 0.975, but reduced the CNN's accuracy from 0.954 to 0.885. For the hybrid, class-wise F1 increased from 0.950 to 0.965 for Reference and from 0.976 to 0.998 for Shadow, while remaining 0.965 for Soiling. Shadow was the only class for which all three hyperspectral models achieved a precision of 1.000. SHAP analysis showed that the best-performing model relied mainly on bands near the short wavelengths (approximately 403--413~nm), with broadly comparable contributions from the three class outputs. Activation maps for soiled samples showed that the learned convolutional filters responded to both the panel busbars and the soiling patch.
\end{abstract}

\noindent\textbf{Keywords:} hyperspectral imaging; RGB imaging; photovoltaic panels; soiling; shading; MobileNetV2; transfer learning; convolutional neural network; SHAP

\section{Introduction}

The global shift from a fossil fuel-based energy system to a renewable energy system is now well established \cite{ref1,ref2}. Since 2003, the renewable energy sector has tripled in size and accounted for about a quarter of global electricity generation growth \cite{ref3}. The IEA has previously forecast a 2400 GW increase in global renewable energy capacity between 2022 and 2027 \cite{ref4}. Solar PV has been a major driver of this growth, making up nearly half of the additional renewable power generation capacity in recent years \cite{ref4}. It is therefore expected to be one of the dominant clean energy sources by 2050. The quality of PV modules is critical to ensure reliable power generation \cite{ref5,ref6,ref7}, provide a resilient supply chain, and underpin energy security. However, PV module performance is susceptible to environmental factors, including weather, high temperatures, and surface soiling, which can cause electrical and mechanical defects such as short circuits and cell cracking \cite{ref8,ref9,ref10}.

PV defects can be classified by their origin, characteristics, and effect on module performance. Rana and Arora \cite{ref11} have classified them as either manufacturing-related or environmental. A manufacturing defect occurs during the manufacturing process due to poor processing, mechanical pressure, or poor handling, and can manifest as surface scratches and cracks in the solar cell. Cracks can also be induced by stresses involved in soldering or by excessive mechanical loads during transport and installation \cite{ref12}. Environmental defects arise during the operational lifetime of the PV module and are related to environmental conditions such as dust deposition and moisture ingress \cite{ref11}. Mellit et al. have proposed another classification \cite{ref13} which differentiates between permanent and temporary faults. Permanent faults include delamination, bubbles, scratches, and burn marks, and these may require repair or replacement of the component. Temporary faults such as partial shading and dust accumulation can generally be remedied by cleaning or removing the external obstruction, and the module itself does not need to be replaced.

Among environmental factors, dust accumulation and partial shading are particularly important because they directly affect the optical characteristics and electrical performance of PV modules. Accumulation of fine dust particles reduces light transmission through the module, reducing power output \cite{ref14}. Dusty panels generally have higher spectral reflectance than clean panels, and this reflectance increases with increasing dust density. A significant increase in spectral reflectance has also been noted in the 450-700nm range for very heavily dusted panels \cite{ref15}. Partial shading also leads to non-uniform illumination across the module and, therefore, reduced solar radiation received by shaded areas. Therefore, it is important to accurately identify both dust accumulation and shading to assess the condition of the PV modules and inform any required maintenance.

Mechanical damage can also significantly affect the reliability and performance of solar cells \cite{ref16}. A single damaged or cracked cell introduced during manufacture can detrimentally affect the performance of the finished PV module. As such, there is a clear need for non-contact, non-destructive techniques to assess the surface and subsurface integrity of silicon wafers and solar cells during production and inspection \cite{ref17}. Optical imaging techniques offer several advantages: they enable rapid data acquisition, are non-destructive, and support high-throughput inspection, making them ideal for both qualitative and quantitative assessment of PV defects \cite{ref18}. A range of imaging techniques has therefore been investigated, including infrared (IR) thermal imaging, electroluminescence (EL), photoluminescence (PL) and conventional RGB imaging. Thermal imaging can detect hotspots and abnormal temperature distributions; EL and PL can detect cell-level defects such as microcracks and electrically inactive regions (again under controlled conditions). RGB imaging uses conventional visible light cameras to detect surface defects such as cracks, dust, and shading. The major benefits of RGB imaging are its low cost, ease of access, and suitability for outdoor and large-scale applications. However, other imaging techniques may require specialist equipment and involve higher operating costs \cite{ref19,ref20}.

Despite the practical benefits of conventional RGB imaging, it provides very little spectral information because it records only three broad color channels. This can be a significant disadvantage when you're trying to characterize the surface in any detail, for example, the level of dust deposition. Hyperspectral imaging (HSI), on the other hand, provides high spectral resolution, extensive information, and continuous spectral coverage. It does this by recording reflectance across many narrow spectral bands, allowing it to characterize subtle variations in surface optical properties and provide more detailed information on different dust deposition scenarios \cite{ref21}. The spectral capability of HSI also enables investigation of surface variation under a wide range of environmental conditions and supports quantitative monitoring of dust accumulation \cite{ref22}.

Hyperspectral imaging systems can be configured in several ways, including the pushbroom approach, which is based on the same principles used in remote sensing instruments \cite{ref23}. The hyperspectral images that they produce contain both spatial and spectral information and can be used to examine variations in reflectance across the PV modules. This in turn can be used to identify and characterize physical defects and surface-related anomalies \cite{ref24}. The issue, of course, is that the amount of spatial and spectral data generated is very large and therefore requires a suitable computational method to extract the features of interest at an acceptable rate.

In recent years, the research community has increasingly explored AI and machine learning approaches for automated condition monitoring and fault detection in PV modules. The idea is that they can reduce reliance on the time-consuming process of manual inspection and the subsequent detailed analysis of images acquired via remote imaging systems \cite{ref25,ref26,ref27}.

Of the AI-based approaches, deep learning has received significant attention because it can extract representative features from image data. CNNs have been extensively researched for image-based fault detection in PV systems, with several architectures (GoogleNet, AlexNet, DenseNet, etc.) developed to meet different requirements for classification accuracy and computational complexity \cite{ref28}. The networks learn the discriminative features from the labeled data. When labeled samples are limited, however, transfer learning can adapt a model pre-trained on a large-scale dataset to the specific PV inspection task. This can reduce the amount of labeled data required, speed up training, and improve generalization performance \cite{ref29}. In this respect, lightweight architectures such as MobileNet are of particular interest, as they reduce the computational burden while still extracting effective features.

MobileNetV2 \cite{ref30} is an efficient architecture which can be adapted via transfer learning for image feature extraction. It's a lightweight network with fast inference times, making it ideal for applications that require rapid processing and have very limited compute. It extracts quite informative visual features (patterns, shapes, textures, etc.) which can then be used for classification \cite{ref31}.

In the RGB domain, various methods have been used to inspect PV installations. Drone-based systems use object detectors (e.g. YOLOv5, YOLO11) to detect panel anomalies, hotspots and dust in images \cite{ref32,ref33}, and fully convolutional networks have been used for soiling localization and power loss prediction from RGB images \cite{ref34}. Many studies rely on classical image analysis, thermal modeling, or geometric techniques rather than learning \cite{ref35,ref36,ref37,ref38,ref39,ref40}. Deep learning is used in much of the work, but it's unclear whether three-channel images can detect the very small differences expected in light soiling.

So far ML on hyperspectral imaging data has been used on PV cells primarily for physical defect and material characterization \cite{ref24,ref41,ref42,ref43,ref44}. Various studies have examined a range of issues, including ingot defects, photoluminescence defects, inactive cells, tandem-cell variations, and cracks. Hyperspectral data on dust has been used to estimate dust amounts rather than classify surface states \cite{ref15}. To our knowledge, no direct comparisons have been made between hyperspectral and RGB images of the same PV surfaces.

This study classifies the surface condition of the silicon PV panels into three states: Reference (clean), Soiling, and Shadow. We compare VNIR hyperspectral cubes with the corresponding RGB images. Because MobileNetV2 requires a 3-channel input, a trainable layer projects the 496 spectral bands into 3 channels (a 1x1 convolution in the standalone MobileNetV2 and a small CNN block in the hybrid), and the resulting representation is then fed into an ImageNet-pretrained MobileNetV2. We train three architectures on both modalities under the same stratified 5-fold cross-validation: a CNN, a standalone MobileNetV2, and a hybrid CNN--MobileNetV2 in which a CNN pre-processing block precedes the pretrained MobileNetV2. The hybrid on the hyperspectral input gives the best result with an accuracy of 97.52\%, a Macro-F1 of 0.976 and a Macro-AUC of 0.996.

Here, we present a per-class performance and interpretability analysis (ROC curves, precision-recall curves, t-SNE plots, SHAP values, and activation maps) to identify the classes and spectral bands where the hyperspectral data improve on the RGB data.

\section{Materials and Methods}

\subsection{Dataset and preprocessing}

Each hyperspectral sample is a cube in HDF5 format with 226 x 50 spatial pixels and 496 spectral bands (covering approx 403-946nm), so each pixel is a 496-value reflectance vector. There are three classes: reference samples (clean panel samples), soiling samples (samples with deposits of dust or other material, often patchy and non-uniform), and shadow samples (samples with partial surface shading). After reviewing the data and removing outliers, we ended up with 1449 samples (499 reference, 499 soiling, and 451 shadow). The camera software also recorded an RGB image of the scene at the time of each acquisition (1413 samples), so we have the corresponding RGB dataset. 36 spectral samples had no associated RGB image, due to incomplete data storage during acquisition. The two datasets are roughly class-balanced, so we used class weighting only as a mild correction.

We resized all images to 128 x 128. As MobileNetV2 requires a 3-channel input \cite{ref30}, the two MobileNetV2-based models included a convolutional layer to reduce the 496 hyperspectral bands down to 3 channels. The pure CNN used a 3x3 conv to map the 496 bands to 32 feature channels. Unlike PCA, the weights are learned from the classification loss, so the spectral reduction is task-dependent.

The learnable layers were trained solely on the training set of each fold. Batch Normalization stats were likewise estimated from the training data only \cite{ref45}, again to prevent any information leakage from the validation folds. For the MobileNetV2-based architectures, the 3-channel representation passed through the standard MobileNetV2 input scaling layer before the backbone. The RGB images (already 3-channel) were fed into the networks with no spectral dimensionality reduction.

\subsection{Model architectures and training}

We developed three architectures, each trained separately on hyperspectral and RGB inputs, for a total of six. The CNN applies a 3x3 convolution to map the input to 32 channels, then uses four 3x3 convolutional blocks (32, 64, 128, and 256 filters) with Batch Normalization, ReLU, max pooling, and Dropout \cite{ref46}, followed by Global Average Pooling and a Dense-64 head. The standalone MobileNetV2 consists of a 1x1 reduction to 3 channels, an ImageNet-pretrained MobileNetV2 \cite{ref30,ref47} with the classification head removed, Global Average Pooling and the classification layers. The CNN--MobileNetV2 hybrid includes a CNN pre-processing block (Conv 3x3 -$>$ 32 -$>$ BN -$>$ ReLU -$>$ Conv 3x3 -$>$ 3 -$>$ BN -$>$ ReLU) applied before the MobileNetV2 backbone, producing a 3-channel representation that matches the input to the pretrained backbone. The pooled features from the backbone are then passed to the classification layers.

The CNN was trained for up to 40 epochs with early stopping patience of 6. The two MobileNetV2 models used a two-stage schedule of up to 20 + 20 epochs with patience of 6. In stage 1, the backbone was frozen and the new layers trained with Adam \cite{ref48} at a learning rate of 0.001. In stage 2, the last 20 backbone layers were unfrozen and fine-tuned at a learning rate of 0.00001. The loss was cross-entropy with class weights proportional to the inverse square root of class frequency, and the batch size was 16. Early stopping was based on the Macro-F1 of the validation fold (best weights were restored), and the learning rate was halved after 3 epochs of no improvement in validation loss. No data augmentation was used.

\subsection{Evaluation and interpretability analysis}

All six configurations were assessed using stratified 5-fold cross-validation (shuffled, seed 42) with 289-290 hyperspectral or 282-283 RGB samples in each validation fold. The reported metrics are accuracy, precision, recall, F1, Macro-F1, one-vs-rest ROC and precision-recall curves (with AUC). Confusion matrices and per-class reports are based on out-of-fold predictions for all samples, and fold-level variability is presented as the std dev of Macro-F1 across the 5 folds. We report a 95\% Wilson interval for each accuracy. As the hyperspectral and RGB datasets do not contain the same samples, we performed an unpaired two-sided Fisher's exact test on the number of correct and incorrect out-of-fold predictions to compare the accuracy of each architecture on the two inputs. We compared model pairs within the same modality using an exact McNemar test on the paired out-of-fold predictions.

The importance of the spectral bands in the hyperspectral models was investigated using SHAP analysis \cite{ref49} to examine the structure of the pre-output features via t-SNE \cite{ref50}, and the response of the convolutional stage of the hybrid by comparing its learned 3x3 filters and activation maps to the classical Sobel (first derivative) and Laplacian (second derivative) filters.

\section{Results and Discussion}

\subsection{Performance of the six configurations}

Table~\ref{tab:1} summarizes the cross-validated performance of the six configurations. The CNN--MobileNetV2 hybrid on hyperspectral input achieved the best accuracy (0.9752), Macro-F1 (0.9759) and Macro-AUC (0.9959) with only 36 errors out of 1449 samples, followed by the standalone MobileNetV2 on hyperspectral input (accuracy 0.9689). The two pretrained models on hyperspectral input were also the most stable across folds (Macro-F1 SDs of 0.0058 and 0.0065). On RGB input, the hybrid (0.9625) just edged out the CNN (0.9540), but the difference was not statistically significant (McNemar p~=~0.26), and the standalone MobileNetV2 was the worst (0.9214). The worst-performing configuration overall was the CNN on hyperspectral input (0.8847).

\begin{table}[!htbp]
\centering
\caption{Cross-validated performance of the six configurations (out-of-fold predictions). The interval is the 95\% Wilson interval for accuracy; SD is the standard deviation of Macro-F1 over the five folds.}
\label{tab:1}
\small
\begin{tabular}{llcccc}
\toprule
Input & Model & Accuracy (95\% CI) & Macro-F1 & \shortstack{Mean fold\\Macro-F1 $\pm$ SD} & Macro-AUC \\
\midrule
HSI & CNN & 0.8847 (0.867--0.900) & 0.8884 & 0.8883 $\pm$ 0.0174 & 0.968 \\
HSI & MobileNetV2 & 0.9689 (0.959--0.977) & 0.9698 & 0.9698 $\pm$ 0.0058 & 0.995 \\
HSI & CNN--MobileNetV2 & 0.9752 (0.966--0.982) & 0.9759 & 0.9760 $\pm$ 0.0065 & 0.996 \\
RGB & CNN & 0.9540 (0.942--0.964) & 0.9556 & 0.9557 $\pm$ 0.0175 & 0.991 \\
RGB & MobileNetV2 & 0.9214 (0.906--0.934) & 0.9232 & 0.9232 $\pm$ 0.0169 & 0.981 \\
RGB & CNN--MobileNetV2 & 0.9625 (0.951--0.971) & 0.9634 & 0.9634 $\pm$ 0.0065 & 0.993 \\
\bottomrule
\end{tabular}
\end{table}

The per-class results of the best model are given in Table~\ref{tab:2}. Shadow was recognized almost perfectly, and Reference and Soiling both achieved very similar F1 scores of around 0.965.

\begin{table}[!htbp]
\centering
\caption{CNN-MobileNetV2 on hyperspectral input, per class (out-of-fold predictions)}
\label{tab:2}
\small
\begin{tabular}{lcccc}
\toprule
Class & Precision & Recall & F1 & Support \\
\midrule
Reference & 0.9585 & 0.9719 & 0.9652 & 499 \\
Soiling & 0.9696 & 0.9599 & 0.9648 & 499 \\
Shadow & 1.0000 & 0.9956 & 0.9978 & 451 \\
\midrule
Macro average & 0.9760 & 0.9758 & 0.9759 & 1449 \\
\bottomrule
\end{tabular}
\end{table}

\begin{figure}[!htbp]
\centering
\includegraphics[width=\linewidth,height=0.82\textheight,keepaspectratio]{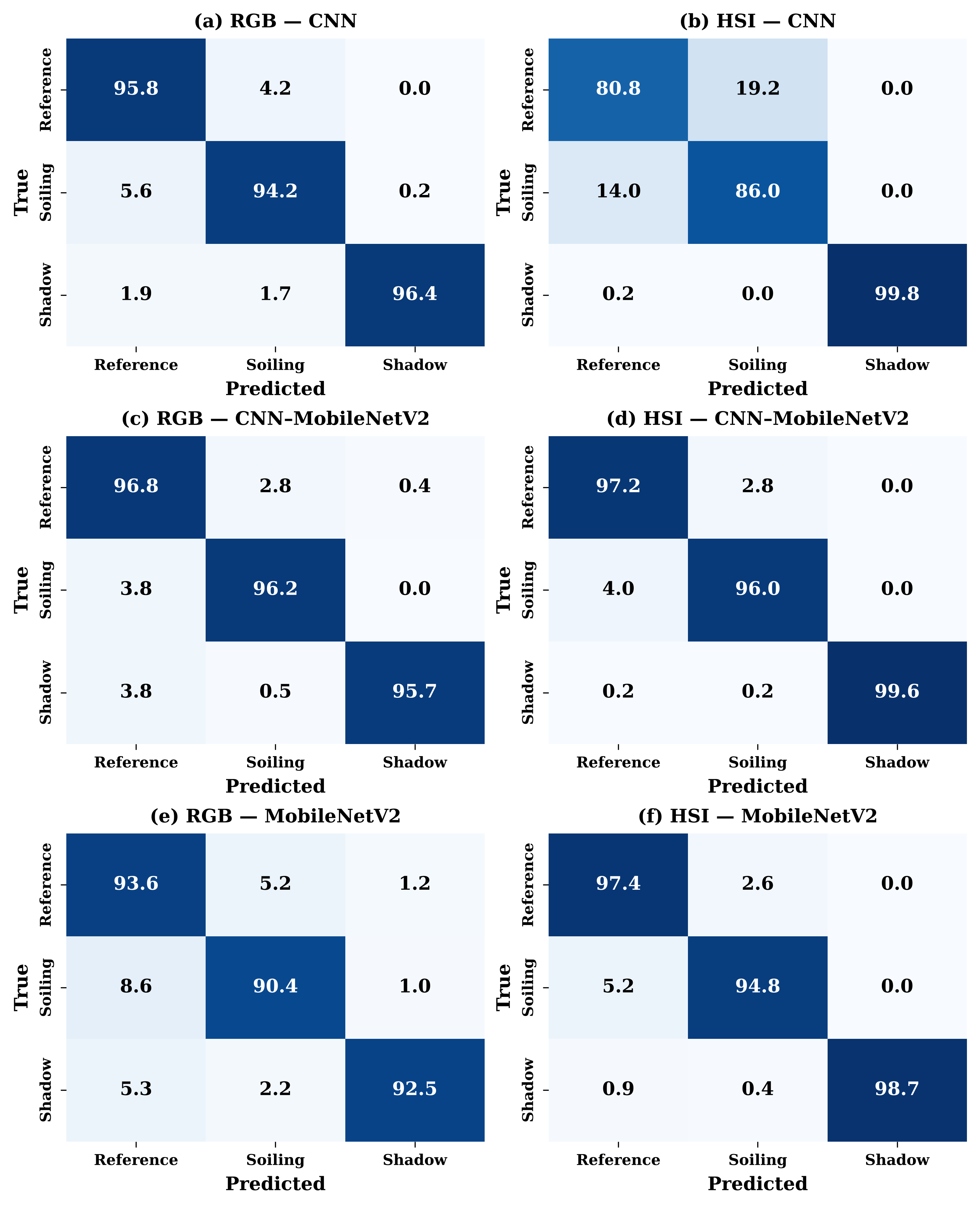}
\caption{Row-normalized confusion matrices (\%) for the six configurations (out-of-fold predictions): CNN (a, b), CNN--MobileNetV2 (c, d) and MobileNetV2 (e, f), each on RGB (left) and hyperspectral (right) input.}
\label{fig:1}
\end{figure}

Of the 499 Soiling samples, 20 were predicted as Reference, and 14 Reference samples were predicted as Soiling, so most errors are between those two classes (Figure~\ref{fig:1}). No sample was incorrectly predicted as Shadow, and only 2 of the 451 Shadow samples were predicted as something else. The CNN on the hyperspectral input also did a very good job at identifying Shadow (F1 0.9989, precision 1.0000). However, it did a lot worse at differentiating between Reference and Soiling (96 of the Reference samples were predicted as Soiling and 70 of the Soiling samples as Reference (F1 0.8284 and 0.8379, respectively)).

\begin{figure}[!htbp]
\centering
\includegraphics[width=\linewidth,height=0.82\textheight,keepaspectratio]{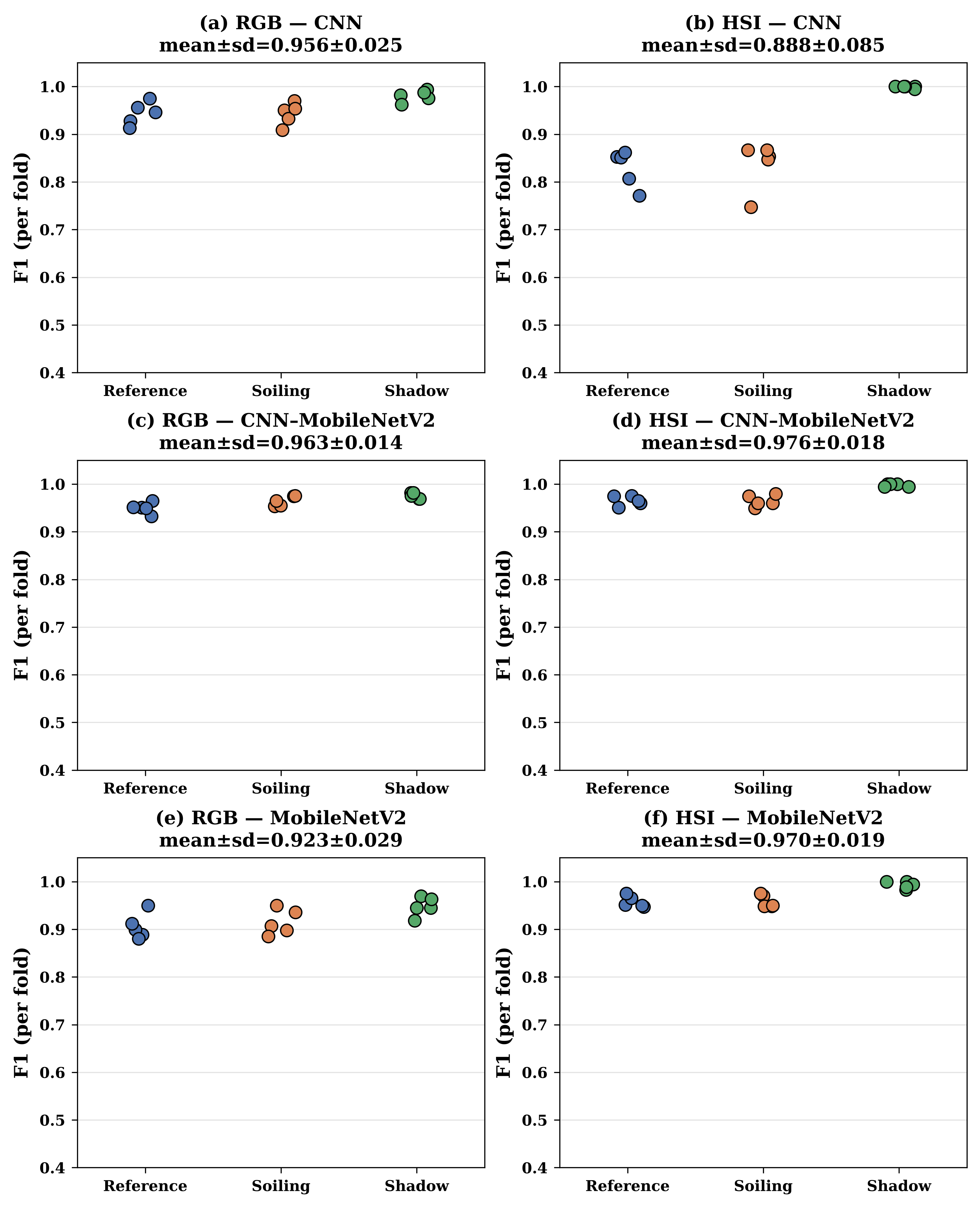}
\caption{F1 for each class for the six configurations. Each point is one CV fold (five points per class and configuration).}
\label{fig:2}
\end{figure}

To assess the stability of the class-wise results, we plot F1 for each class across the 5 folds for all 6 configurations in Figure~\ref{fig:2}. On hyperspectral input, both pretrained models consistently achieved Reference and Soiling F1 scores of approximately 0.95--0.98 and Shadow F1 scores approaching 1.0 across all folds.

The hyperspectral CNN performed similarly at separating shadow, but its Reference and Soiling F1 were considerably lower, at around 0.75--0.88. On RGB input, shadow was less reliable, with the two MobileNetV2-based models achieving F1 for shadow around 0.92--1.00, whereas the RGB CNN maintained Reference and Soiling F1 around 0.92--0.97, better than the hyperspectral CNN. The difference between the modalities is therefore class- and architecture-dependent.

\begin{figure}[!htbp]
\centering
\includegraphics[width=\linewidth,height=0.82\textheight,keepaspectratio]{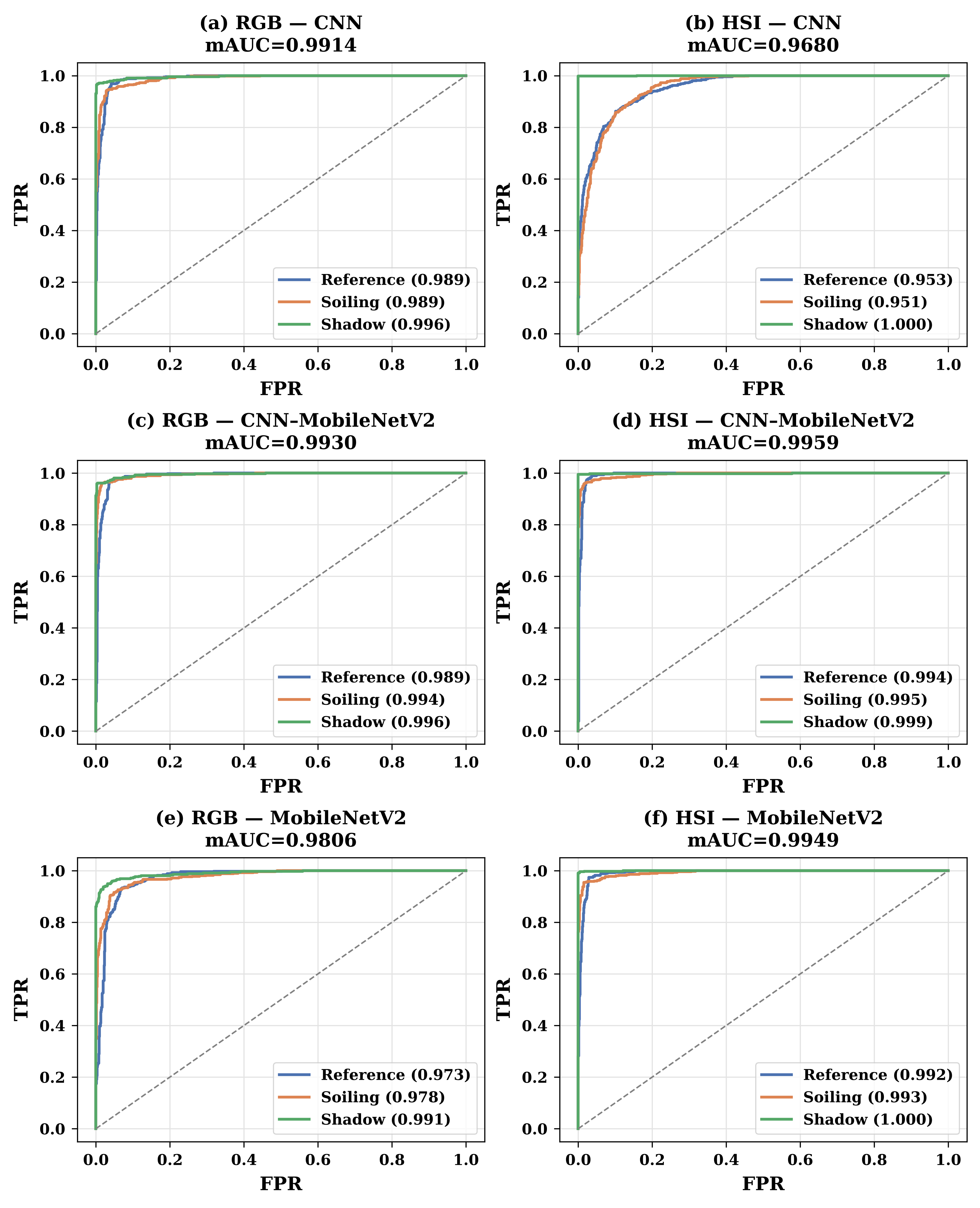}
\caption{One-vs-rest ROC curves with per-class AUC and Macro-AUC for the six configurations.}
\label{fig:3}
\end{figure}

\begin{figure}[!htbp]
\centering
\includegraphics[width=\linewidth,height=0.82\textheight,keepaspectratio]{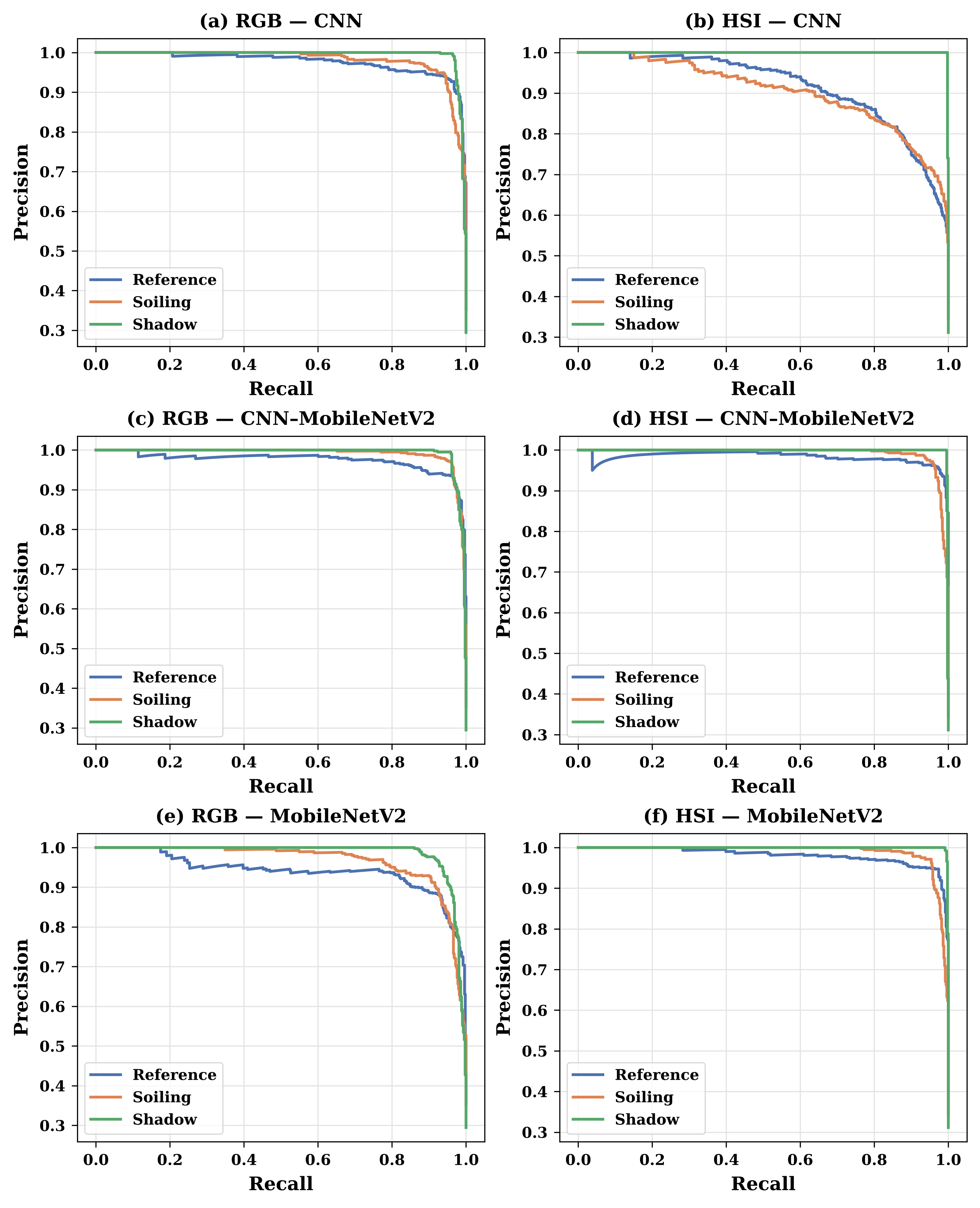}
\caption{One-vs-rest precision-recall curves for the six configurations.}
\label{fig:4}
\end{figure}

The ROC and precision-recall analyses reach the same conclusion (Table~\ref{tab:3} and Figures~\ref{fig:3} and~\ref{fig:4}). All the configurations achieved a Macro-AUC of 0.968 or greater. All three hyperspectral models separated Shadow almost perfectly (AUC 0.999 to 1.000), and somewhat less so on the RGB (0.991 to 0.996). The differences between the architectures are largely in the Reference and Soiling classes, where the AUC ranges from around 0.95 for the hyperspectral CNN to 0.994-0.995 for the hyperspectral hybrid. The precision-recall curves for the hyperspectral CNN for these two classes decline steadily as recall increases (Figure~\ref{fig:4}b). The precision-recall curves for the hyperspectral pretrained models stay near 1 even at high recall.

\begin{table}[!htbp]
\centering
\caption{Per-class one-vs-rest AUC from the out-of-fold probabilities.}
\label{tab:3}
\small
\begin{tabular}{llcccc}
\toprule
Input & Model & Reference & Soiling & Shadow & Macro \\
\midrule
HSI & CNN & 0.953 & 0.951 & 1.000 & 0.968 \\
HSI & MobileNetV2 & 0.992 & 0.993 & 1.000 & 0.995 \\
HSI & CNN--MobileNetV2 & 0.994 & 0.995 & 0.999 & 0.996 \\
RGB & CNN & 0.989 & 0.989 & 0.996 & 0.991 \\
RGB & MobileNetV2 & 0.973 & 0.978 & 0.991 & 0.981 \\
RGB & CNN--MobileNetV2 & 0.989 & 0.994 & 0.996 & 0.993 \\
\bottomrule
\end{tabular}
\end{table}

\subsection{Hyperspectral versus RGB input}

Table~\ref{tab:4} compares the two modalities model by model. For the standalone MobileNetV2, hyperspectral input was better than RGB (accuracy increased from 0.9214 to 0.9689, a 4.7-point improvement, Fisher p~=~2.1 $\times$ 10$^{-8}$). For the hybrid, the improvement was smaller and not significant (0.9625 to 0.9752, 1.3 points, p~=~0.053), and the Wilson intervals for the two accuracies overlap. For the CNN, the effect was the reverse, with accuracy dropping from 0.9540 on RGB to 0.8847 on hyperspectral (6.9 points, p~=~6.4 $\times$ 10$^{-12}$). Within each modality, McNemar's test showed that on RGB the hybrid was not significantly better than the CNN (p~=~0.26), though both were significantly better than the standalone MobileNetV2 (p~$<$~0.001 for both). On hyperspectral input, both of the pretrained models were significantly better than the CNN (p~$<$~0.001), but the hybrid was not significantly better than the standalone MobileNetV2 (p~=~0.29). On RGB images, the CNN and hybrid performed similarly, and MobileNetV2 performed the worst. On hyperspectral images, the two pretrained models performed best, and the CNN performed the worst.

\begin{table}[!htbp]
\centering
\caption{Hyperspectral (HSI) versus RGB input for the three models. Mean fold F1 is the mean Macro-F1 over the five folds (with standard deviation); p is from a two-sided Fisher's exact test on the out-of-fold accuracies.}
\label{tab:4}
\footnotesize
\setlength{\tabcolsep}{3.5pt}
\begin{tabular}{llccccccc}
\toprule
Model & Input & Accuracy & \shortstack{Mean fold\\F1 $\pm$ SD} & \shortstack{F1\\Reference} & \shortstack{F1\\Soiling} & \shortstack{F1\\Shadow} & \shortstack{Soiling\\recall} & \shortstack{p (HSI\\vs RGB)} \\
\midrule
CNN & HSI & 0.8847 & 0.8883 $\pm$ 0.0174 & 0.8284 & 0.8379 & 0.9989 & 0.8597 & 6.4 $\times$ 10$^{-12}$ \\
CNN & RGB & 0.9540 & 0.9557 $\pm$ 0.0175 & 0.9436 & 0.9428 & 0.9804 & 0.9419 &  \\
MobileNetV2 & HSI & 0.9689 & 0.9698 $\pm$ 0.0058 & 0.9576 & 0.9585 & 0.9933 & 0.9479 & 2.1 $\times$ 10$^{-8}$ \\
MobileNetV2 & RGB & 0.9214 & 0.9232 $\pm$ 0.0169 & 0.9057 & 0.9157 & 0.9483 & 0.9038 &  \\
CNN--MobileNetV2 & HSI & 0.9752 & 0.9760 $\pm$ 0.0065 & 0.9652 & 0.9648 & 0.9978 & 0.9599 & 0.053 \\
CNN--MobileNetV2 & RGB & 0.9625 & 0.9634 $\pm$ 0.0065 & 0.9498 & 0.9648 & 0.9755 & 0.9619 &  \\
\bottomrule
\end{tabular}
\end{table}

The errors fall into two groups: confusions between Reference and Soiling and confusions involving Shadow. The two modalities behave differently in each case (Table~\ref{tab:5}). With hyperspectral input, Shadow precision was 1.000 for all three models (no Reference or Soiling sample was predicted as Shadow), and the number of errors involving Shadow dropped dramatically from 16, 42, and 20 on RGB to 1, 6, and 2 for the CNN, MobileNetV2, and the hybrid, respectively. On RGB, most errors involved Shadow samples being predicted as Reference (8, 22, and 16) and Reference samples being predicted as Shadow (0, 6, and 2). The situation with Reference and Soiling was quite different. With the pretrained models, confusion with hyperspectral input decreased for MobileNetV2 (69 to 39) but not for the hybrid (33 to 34), and the hybrid's Soiling recall was essentially the same on RGB (0.962) and hyperspectral input (0.960). The hyperspectral CNN performed very poorly in this respect, with 166 Reference-Soiling confusions compared to 49 on RGB.

\begin{table}[!htbp]
\centering
\caption{Out-of-fold errors by type (with \% of the total dataset given in parentheses).}
\label{tab:5}
\small
\begin{tabular}{llccc}
\toprule
Model & Input & Reference $\leftrightarrow$ Soiling & Involving Shadow & Total errors \\
\midrule
CNN & HSI & 166 (11.5\%) & 1 (0.1\%) & 167 \\
CNN & RGB & 49 (3.5\%) & 16 (1.1\%) & 65 \\
MobileNetV2 & HSI & 39 (2.7\%) & 6 (0.4\%) & 45 \\
MobileNetV2 & RGB & 69 (4.9\%) & 42 (3.0\%) & 111 \\
CNN--MobileNetV2 & HSI & 34 (2.3\%) & 2 (0.1\%) & 36 \\
CNN--MobileNetV2 & RGB & 33 (2.3\%) & 20 (1.4\%) & 53 \\
\bottomrule
\end{tabular}
\end{table}

The main advantage of the hyperspectral data is observed for the Shadow class. Shadows produce a broad reduction in the measured reflectance across the full 403--946~nm spectrum (including the near-infrared region absent from RGB imagery). Consistent with this, none of the hyperspectral models assigned the Shadow label to an unshaded sample.

Soiling, on the other hand, manifests as visible patches on the panel, and much of the information that distinguishes it from a clean panel is spatial and already present in the RGB images. That's consistent with the hybrid's nearly identical Soiling recall on RGB (0.962) and hyperspectral input (0.960).

The CNN reversal suggests the hyperspectral data is only useful when the network can use it. The CNN has to learn the spectral reduction and all its spatial filters from the 1160 training cubes per fold (each cube having 496 bands). The MobileNetV2-based models, on the other hand, have a pretrained backbone that provides generic spatial filters, so the model primarily learns the spectral projection and classification layers from the data. With three-channel RGB input, the same CNN did very well. Adding the CNN pre-processing block to MobileNetV2 benefited RGB (+4.1 points) more than hyperspectral (+0.6 points), which may be because the learned 1x1 projection already adapts the input to the task on hyperspectral data. McNemar's test found no significant difference between the hybrid and the standalone MobileNetV2 on the hyperspectral input (p=0.29), but it did find a significant advantage for the hybrid on the RGB (p$<$0.001). Two issues remain to be resolved. First, reducing the 496 spectral bands to just 3 channels may lose information, even if it allows us to use ImageNet weights. Secondly, MobileNetV2 was trained on natural RGB images \cite{ref47}, so its learned features may not be ideal for capturing the characteristics of a reflectance spectrum. Early stopping was based on the Macro-F1 of the validation fold, so the cross-validated scores are slightly optimistic and would need to be confirmed on fully held-out data.

\subsection{Feature space, spectral band importance and learned filters}

\begin{figure}[!htbp]
\centering
\includegraphics[width=\linewidth,height=0.82\textheight,keepaspectratio]{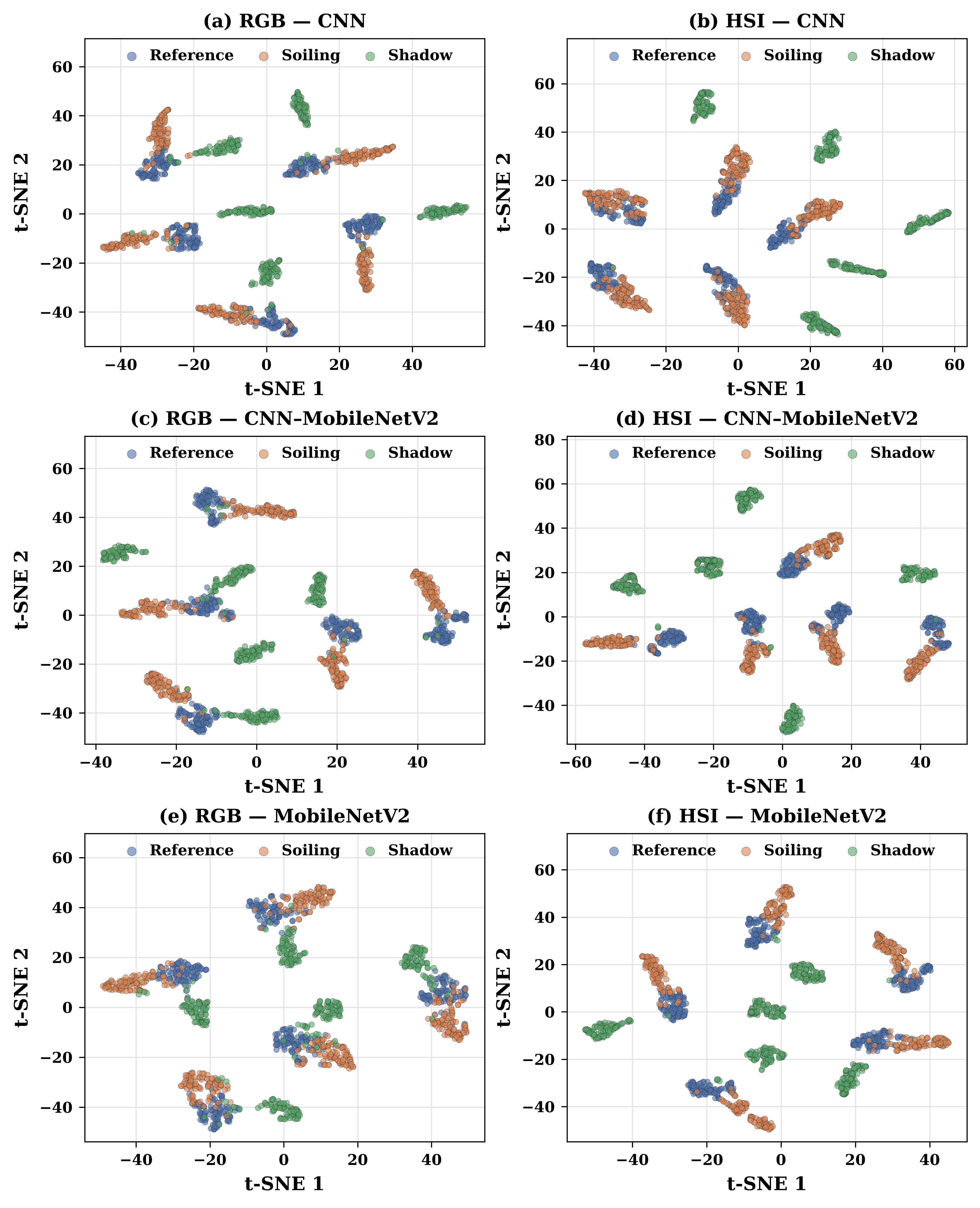}
\caption{t-SNE of the features before the output layer for the six configurations.}
\label{fig:5}
\end{figure}

To see what the models have learned, we embedded the features prior to the output layer using t-SNE (Figure~\ref{fig:5}). In all three hyperspectral models, Shadow forms very distinct clusters away from the other classes. In the RGB models, the situation is somewhat different, with some Shadow points lying adjacent to the Reference clusters, again consistent with the confusion results in Table~\ref{tab:5}. Reference and Soiling form adjacent, partially overlapping clusters in all configurations, with the hyperspectral CNN in particular showing a lot of overlap. The embedding pools features from the 5-fold models, so each class appears as several clusters that may partly reflect the fold of origin; it's purely a qualitative aid, and the axes have no physical interpretation.

\begin{figure}[!htbp]
\centering
\includegraphics[width=\linewidth,height=0.82\textheight,keepaspectratio]{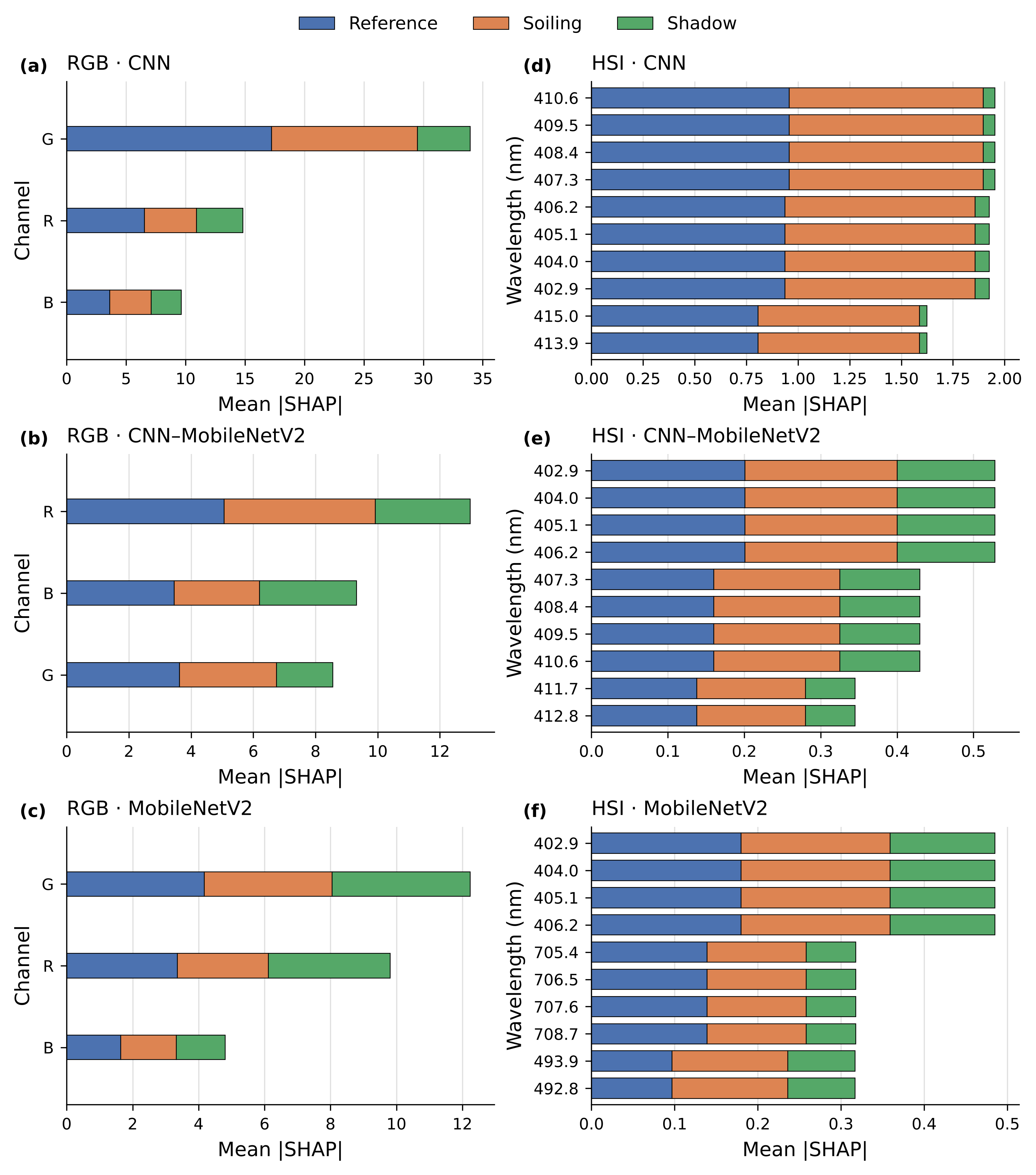}
\caption{The ten most important features for each model, ranked by the mean absolute SHAP value over all explained samples and the three class outputs (N=90 explained samples; 30 per class). (a-c) RGB models: (a) CNN, (b) CNN-MobileNetV2 and (c) MobileNetV2, for the three channels R, G and B. (d-f) Hyperspectral models: (d) CNN, (e) CNN-MobileNetV2 and (f) MobileNetV2, for the 496 spectral bands.}
\label{fig:6}
\end{figure}

SHAP analysis showed differences in the features driving model predictions across architectures for both input modalities (Fig.~\ref{fig:6}a--f). For the RGB models (Fig.~\ref{fig:6}a--c), the CNN (Fig.~\ref{fig:6}a) was overwhelmingly dominated by the green channel, with red and blue in second and third place, respectively. The Reference and Soiling outputs were the most important contributors to the prediction, with Shadow being the smallest, particularly for the green channel. The CNN--MobileNetV2 (Fig.~\ref{fig:6} b) had red as the most important channel, followed by blue and green. The contributions from the three class outputs were broadly similar. The standalone MobileNetV2 (Fig.~\ref{fig:6}c) had green as the most important channel, followed by red and blue, with again all three class outputs making substantial contributions. Blue was clearly the least important channel in this model. For the hyperspectral models (Fig.~\ref{fig:6} d--f), the CNN (Fig.~\ref{fig:6} d) was concentrated in the ten most important bands at the short wavelengths (between 402.9 and 415.0~nm), again with the Reference and Soiling outputs being the most important and the Shadow contribution the smallest. The CNN--MobileNetV2 (Fig.~\ref{fig:6}e) was also concentrated in the short wavelengths (between 402.9 and 412.8~nm), though the attributions were more evenly distributed across the three class outputs. The standalone MobileNetV2 (Fig.~\ref{fig:6}f) used a much wider range of spectral bands, with the largest attributions to the bands between 402.9 and 406.2~nm, followed by the bands around 492.8--493.9~nm and 705.4--708.7~nm with the three class outputs again making broadly similar contributions. Because the hyperspectral attributions were calculated for groups of four adjacent bands and the contribution was split equally across the bands in each group, bands within the same group will have identical values. The results should therefore be interpreted at the level of spectral ranges rather than individual bands. SHAP shows what each model is relying on, not a causal effect. Attribution scales also differ across models and modalities, so only relative rankings within a model are meaningful.

\begin{figure}[!htbp]
\centering
\includegraphics[width=0.8\linewidth]{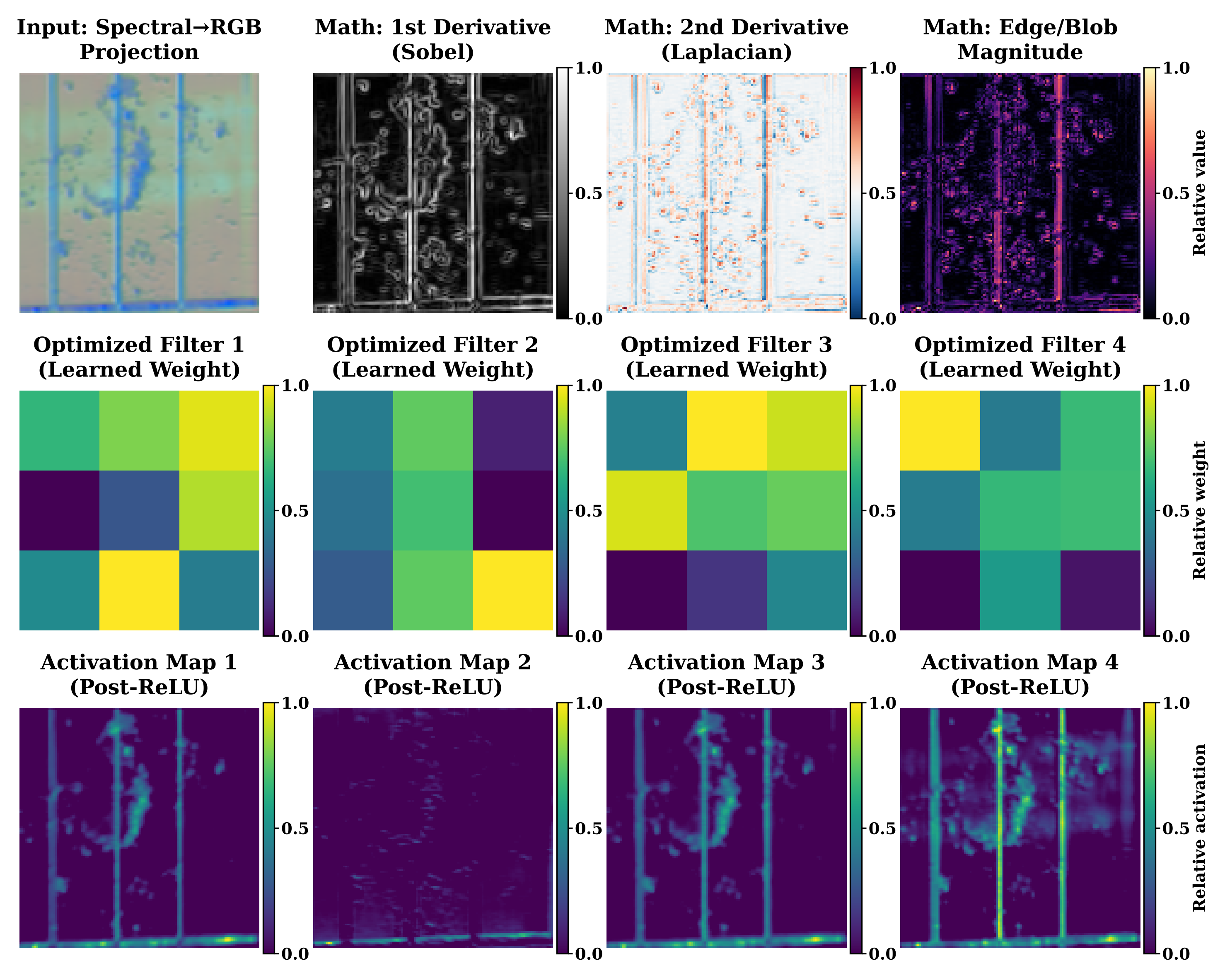}
\caption{Example input, first- and second-derivative images, learned 3x3 filters, and activation maps of the CNN-MobileNetV2 hybrid on hyperspectral input.}
\label{fig:7}
\end{figure}

Figure~\ref{fig:7} shows the three-channel input from the CNN pre-processing block of the hyperspectral hybrid for a typical soiled sample, the first- and second-derivative images, four learned 3x3 filters, and the corresponding activation maps. The first, third, and fourth activation maps all follow the busbars of the panel and respond to the soiling patch, with the fourth being the most responsive. The second map responds only very weakly. This is again consistent with the spatial nature of the soiling and suggests the network is combining the panel's geometry with the local deposit pattern.

\FloatBarrier
\section{Conclusion}

This work examined surface condition classification of silicon PV panels (Reference, Soiling, and Shadow) using a CNN, a standalone MobileNetV2, and a CNN-MobileNetV2 hybrid. The classification was performed on visible-near infrared hyperspectral cubes as well as RGB images of the same scenes. Explainability analysis was used to determine where and why the hyperspectral input added value over the RGB input. With hyperspectral input, the hybrid (CNN pre-processing block followed by the pretrained MobileNetV2 backbone) achieved the best nominal accuracy (0.975), Macro-F1 (0.976) and Macro-AUC (0.996). The gain of the hybrid over the standalone MobileNetV2 with hyperspectral input was not statistically significant (McNemar test, p=0.29), and its gain from hyperspectral over RGB input was also not significant (Fisher's exact test, p=0.053). The benefit of the hyperspectral input was class-specific and architecture-dependent. For the MobileNetV2-based models, it dramatically reduced the number of Shadow errors and, for the standalone MobileNetV2, improved Reference-Soiling separation. The RGB and hyperspectral inputs performed similarly in terms of Soiling recognition. The Explainability analysis was in line with this: in all the hyperspectral models, the Shadow class formed its own distinct cluster in the feature space; the hybrid made use of bands near the short-wavelength edge (approx 403-413nm) with broadly similar contributions from the three class outputs, and the learned filters were responsive to both the panel busbars and the spatial pattern of the soiling. The next step is to validate this on paired data acquired at independent sites using a dedicated RGB camera and under a range of acquisition conditions.

\end{document}